\ifdefined\pdfobjcompresslevel\pdfobjcompresslevel=0\relax\fi
\ifdefined\pdfsuppressptexinfo\pdfsuppressptexinfo=15\relax\fi
\ifdefined\pdfinfoomitdate\pdfinfoomitdate=1\relax\fi
\documentclass[letterpaper]{article}
\usepackage{fancyhdr,natbib,times}
\setcitestyle{authoryear,round,citesep={;},aysep={,},yysep={;}}

\makeatletter
\def\maketitle{\par
\begingroup
   \def\thefootnote{\fnsymbol{footnote}}
   \def\@makefnmark{\hbox to 0pt{$^{\@thefnmark}$\hss}}

   \long\def\@makefntext##1{\parindent 1em\noindent
                            \hbox to1.8em{\hss $\m@th ^{\@thefnmark}$}##1}
   \@maketitle \@thanks
\endgroup
\setcounter{footnote}{0}
\let\maketitle\relax \let\@maketitle\relax
\gdef\@thanks{}\gdef\@author{}\gdef\@title{}\let\thanks\relax}

\def\section{\@startsection {section}{1}{\z@}{-2.0ex plus
    -0.5ex minus -.2ex}{1.5ex plus 0.3ex
minus0.2ex}{\large\sc\raggedright}}

\def\subsection{\@startsection{subsection}{2}{\z@}{-1.8ex plus
-0.5ex minus -.2ex}{0.8ex plus .2ex}{\normalsize\sc\raggedright}}
\def\subsubsection{\@startsection{subsubsection}{3}{\z@}{-1.5ex
plus      -0.5ex minus -.2ex}{0.5ex plus
.2ex}{\normalsize\sc\raggedright}}
\def\paragraph{\@startsection{paragraph}{4}{\z@}{1.5ex plus
0.5ex minus .2ex}{-1em}{\normalsize\bf}}
\skip\footins 9pt plus 4pt minus 2pt
\def\footnoterule{\kern-3pt \hrule width 12pc \kern 2.6pt }
\leftmargini\leftmargin \leftmarginii 2em
\def\@listi{\leftmargin\leftmargini}
\def\@listii{\leftmargin\leftmarginii
   \labelwidth\leftmarginii\advance\labelwidth-\labelsep
   \topsep 2pt plus 1pt minus 0.5pt
   \parsep 1pt plus 0.5pt minus 0.5pt
   \itemsep \parsep}
\def\@listiii{\leftmargin\leftmarginiii
    \labelwidth\leftmarginiii\advance\labelwidth-\labelsep
    \topsep 1pt plus 0.5pt minus 0.5pt
    \parsep \z@ \partopsep 0.5pt plus 0pt minus 0.5pt
    \itemsep \topsep}
\def\@listiv{\leftmargin\leftmarginiv
     \labelwidth\leftmarginiv\advance\labelwidth-\labelsep}
\def\@listv{\leftmargin\leftmarginv
     \labelwidth\leftmarginv\advance\labelwidth-\labelsep}
\def\@listvi{\leftmargin\leftmarginvi
     \labelwidth\leftmarginvi\advance\labelwidth-\labelsep}

\def\normalsize{\@setsize\normalsize{11pt}\xpt\@xpt}
\def\small{\@setsize\small{10pt}\ixpt\@ixpt}
\def\footnotesize{\@setsize\footnotesize{10pt}\ixpt\@ixpt}
\def\scriptsize{\@setsize\scriptsize{8pt}\viipt\@viipt}
\def\tiny{\@setsize\tiny{7pt}\vipt\@vipt}
\def\large{\@setsize\large{14pt}\xiipt\@xiipt}
\def\Large{\@setsize\Large{16pt}\xivpt\@xivpt}
\def\LARGE{\@setsize\LARGE{20pt}\xviipt\@xviipt}
\def\huge{\@setsize\huge{23pt}\xxpt\@xxpt}
\def\Huge{\@setsize\Huge{28pt}\xxvpt\@xxvpt}

\makeatother
\usepackage[utf8]{inputenc}
\usepackage[T1]{fontenc}
\usepackage[hidelinks]{hyperref}
\usepackage{url}
\usepackage{booktabs}
\usepackage{graphicx}
\usepackage{amsmath}
\usepackage{amssymb}

\usepackage{xcolor}
\usepackage{colortbl}
\usepackage{placeins}
\definecolor{palapricot}{HTML}{DCEAD5}
\definecolor{palblue}{HTML}{8FC0DE}

\usepackage[skins]{tcolorbox}
\usepackage{fontawesome5}
\definecolor{rfblue}{HTML}{1559A8}
\definecolor{rfbluebg}{HTML}{F2F7FF}

\renewenvironment{abstract}{\begin{tcolorbox}[enhanced, colback=rfbluebg, colframe=rfblue,
    boxrule=0.6pt, arc=2.5mm, left=7mm, right=7mm, top=3.5mm, bottom=4mm]
  \centerline{\large\sc\color{rfblue}Abstract}\vspace{1ex}\noindent\ignorespaces
}{\par\vspace{1.2ex}\noindent{\color{rfblue}\faGithub}~{\bfseries Code:}~\href{https://github.com/LitaoGuo/ReadFirst}{\color{rfblue}\texttt{https://github.com/LitaoGuo/ReadFirst}}\end{tcolorbox}\vskip 1.5ex
}

\makeatletter
\newcommand{\rfdate}{\the\year-\two@digits{\month}-\two@digits{\day}}

\def\@maketitle{\vbox{\hsize\textwidth
  \vskip -0.6in
  \hbox to\textwidth{\includegraphics[height=12mm]{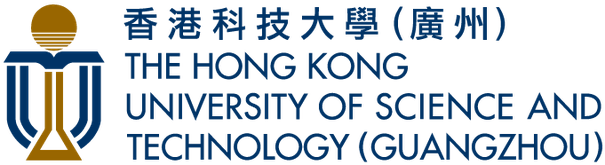}\hfil\rfdate}\vskip 0.09in
  {\color{rfblue}\hrule height 0.6pt}\vskip 0.2in
  \centering
  {\LARGE\sc \@title\par}\vskip 0.18in
  {\color{rfblue}\hrule height 0.6pt}\vskip 0.14in
  \begin{tabular}[t]{c}\@author\end{tabular}\par
  \vskip 0.06in}}
\makeatother
\fancypagestyle{arxivfirst}{\fancyhf{}\cfoot{\thepage}}
\newcommand{\readfirst}{\textsc{ReadFirst}}
\definecolor{deltared}{HTML}{A23B2E}
\newcommand{\dlt}[1]{{\footnotesize\textcolor{deltared}{(#1)}}}
\hypersetup{pdfcreator={},pdfproducer={},pdftitle={Readfirst: Reframing Long-Video Question Answering around Textual Evidence},pdfauthor={Litao Guo, Xinli Xu, Jiawei Feng, Jiantao Lin, Harold Haodong Chen, Zixin Zhang, Man CHEN, Ying-Cong Chen}}

\title{Readfirst: Reframing Long-Video Question Answering around Textual Evidence}

\author{\textbf{Litao Guo$^{1*}$\quad Xinli Xu$^{1*}$\quad Jiawei Feng$^{1}$\quad Jiantao Lin$^{1}$}\\
\textbf{Harold Haodong Chen$^{1,2}$\quad Zixin Zhang$^{1}$\quad Man CHEN$^{1}$\quad Ying-Cong Chen$^{1,2\dagger}$}\\[3pt]
$^{1}$The Hong Kong University of Science and Technology (Guangzhou)\\
$^{2}$The Hong Kong University of Science and Technology}

\begin{document}

\maketitle
\thispagestyle{arxivfirst}
\suppressfloats[t]
\lhead{Preprint}
\begingroup
\renewcommand{\thefootnote}{\fnsymbol{footnote}}
\footnotetext[1]{Equal contribution.}
\footnotetext[2]{Corresponding author.}
\endgroup

\begin{abstract}
Long-video question answering requires finding and integrating evidence
across different parts of a recording, yet examining the entire video
for each question is often impractical. A common approach combines
textual cues and visual observations to provide a fuller basis for
answering. In our modality comparison, however, we find that in longer
duration groups, using the language track alone can yield higher
accuracy than using either sampled frames alone or both inputs together.
The accuracy gain from adding frames declines across longer duration
groups, from $+14.6$ percentage points in the shortest group to $-13.7$
in the longest group on Video-MME.
These observations motivate us to rethink how evidence is organized for
long-video question answering. We propose \readfirst{}, a framework that
organizes reasoning and answering around textual evidence. \readfirst{}
distills speech, visual events, and on-screen text into a multiscale
textual memory offline, then integrates clues from the original language
track or retrieved textual records to form an answer. Only when
reasoning over the available text leaves the answer unresolved does
\readfirst{} revisit the question by combining the existing evidence
with visual observations from relevant video segments. With GPT-5,
\readfirst{} achieves state-of-the-art performance across five long-video
question answering benchmarks, reaching 74.1\% average accuracy and
answering over 90\% of questions on average using textual evidence alone.
\end{abstract}

\section{Introduction}
\label{sec:introduction}

Video question answering has outgrown the clip. Benchmarks have advanced
from seconds-long segments to hour-scale footage and multi-day egocentric
logs \citep{wang2024lvbench, chandrasegaran2024hourvideo, yang2025egolife},
and the field has met that growth by making models look harder. Frontier
systems such as GPT-5 \citep{openai2025gpt5}, Gemini
\citep{google2025gemini} and Qwen3-VL \citep{bai2025qwen3vl} ingest frames
directly; open systems push more footage through the visual pathway with
hierarchical token compression \citep{li2024videochatflash}, spatiotemporal
downsampling \citep{shen2025longvu} and fixed-size visual memories
\citep{song2024moviechat, he2024malmm}; and reinforcement learning sharpens
temporal grounding \citep{wang2025timer1, wang2025videorts}. Agentic systems
carry the same commitment into memory, culminating in engines that maintain
episodic, semantic and visual banks with GPU embedding retrieval
\citep{lin2025hippomm, long2026m3agent, tian2025egor1, yeo2026worldmm}.
Many such systems continue to acquire and process visual evidence at query
time, an approach that suits minute-scale video, where a frame budget covers
the whole clip. However, as footage stretches toward hours, that approach
meets a structural obstacle.

The obstacle originates from simple arithmetic. A fixed evaluation budget
shows a model a few dozen frames regardless of length, so the budget that
covers every frame of a one-minute clip covers only a vanishing fraction of
an hour, and watching degrades into blind sampling. This collapse is well
recognised. The community has responded by compressing more footage into the
budget \citep{li2024videochatflash, shen2025longvu}, selecting frames more
cleverly \citep{tang2025aks, videoagent2024, xie2025videomtr}, and
consolidating past observations into memory \citep{song2024moviechat,
lin2025hippomm, yeo2026worldmm}. In these approaches, visual evidence can
enter the query process directly as sampled frames or through memory
retrieval. In this work, we report two observations that motivate
reconsidering the role of textual evidence in long-video question answering.
First, as videos lengthen, the
language of the footage, its speech, narration and on-screen text, answers a
growing share of what is asked on its own. With the model and prompt held
fixed, accuracy from the language track alone climbs steadily with duration,
while accuracy from frames collapses. Second, frames added on top of the
language track stop helping as duration grows, and their marginal value
turns negative at the longest durations.

\begin{figure}[tbp]
\centering
\includegraphics[width=0.9\textwidth]{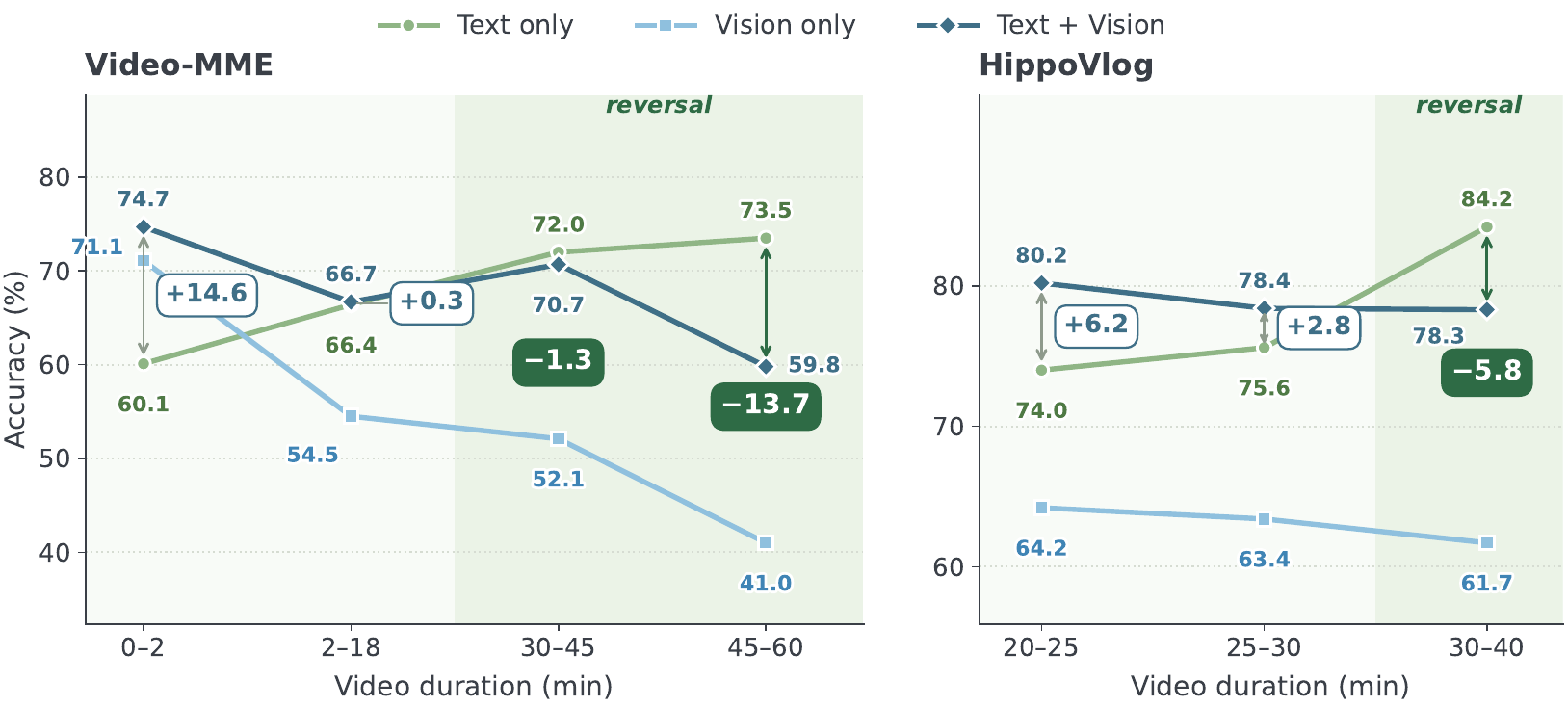}
\caption{\textbf{The marginal value of looking decays with duration.}
Accuracy of MiniMax-M3 given the language track alone (\emph{Text
only}), visual input alone (\emph{Vision only}), or both (\emph{Text +
Vision}); boxed numbers give the per-tier gap Text{+}Vision~$-$~Text. On
Video-MME (left), text climbs $60.1\to73.5$ while frames collapse
$71.1\to41.0$, and the gain from adding frames shrinks from $+14.6$ to
$-13.7$; on HippoVlog (right), the same decay runs $+6.2\to-5.8$. The
value of added visual input decays monotonically with duration and turns
negative on both benchmarks.}
\label{fig:motivation}
\end{figure}

To examine both observations, we conduct a controlled modality ablation. The
same model answers the same questions from the language track alone, from
sampled frames alone, or from both together, swept across the full duration
range of Video-MME and replicated on HippoVlog. The results,
summarised in Figure~\ref{fig:motivation}, confirm both observations.
Text-only accuracy climbs with duration while frames-only collapses, and the
gain from adding frames to text shrinks tier by tier, from $+14.6$ points on
the shortest clips to below zero at the longest tier of each benchmark.

\begin{figure}[tbp]
\centering
\includegraphics[width=0.9\textwidth]{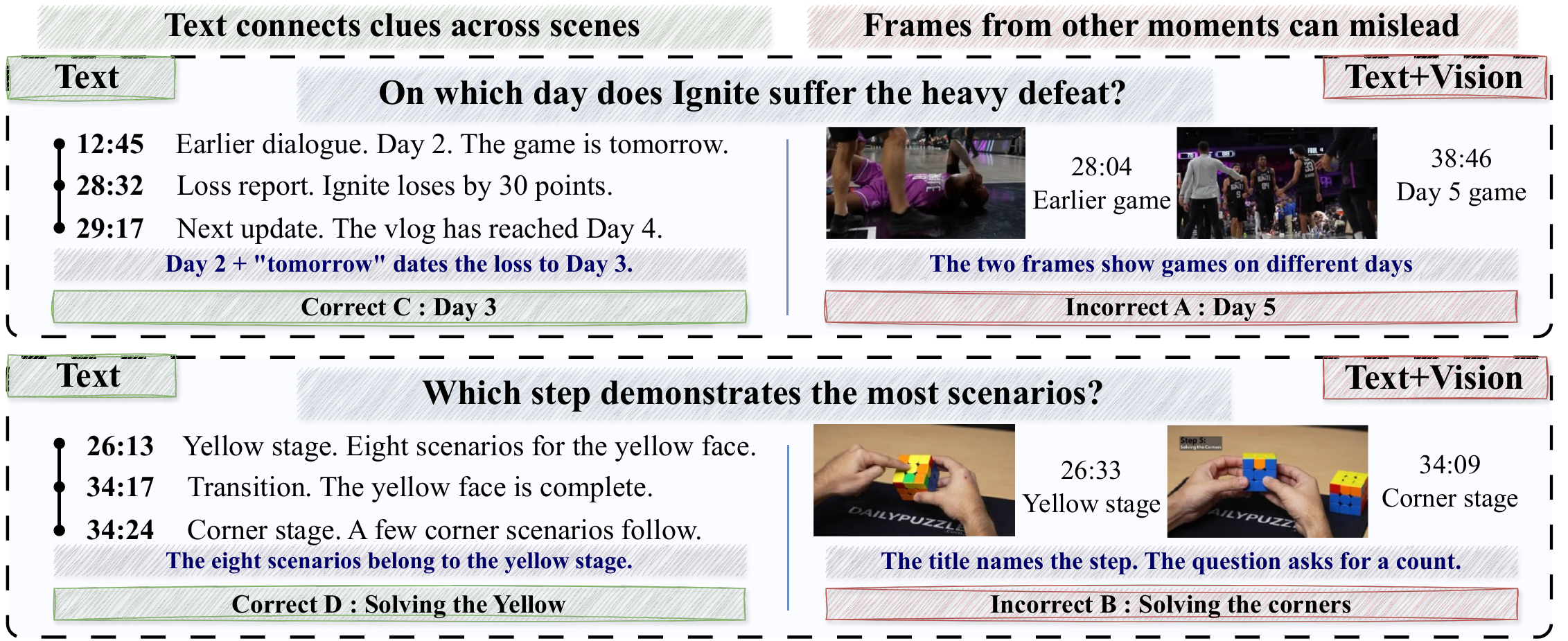}
\caption{\textbf{Qualitative examples of text-based reasoning and errors after adding frames.}
For each question, both MiniMax-M3 runs use the same question, options,
and original subtitles. The right panels show two of the 16 uniformly
sampled frames supplied to the joint-input run.}
\label{fig:motivation-cases}
\end{figure}

Figure~\ref{fig:motivation-cases} shows how text supports answering by
connecting clues across time. Earlier dialogue dates a basketball game,
and a later report identifies the loss. In a cube tutorial, the narrated
scenario counts and transitions between steps identify the relevant stage.
MiniMax-M3 answers both questions correctly from subtitles alone and
switches to incorrect choices after receiving sampled frames.

The arithmetic that breaks a query-time budget does not bind an offline
one. Perception run before any question arrives covers the whole recording at
a steady rate, and what it writes down is text, the medium these measurements
show holding up as footage lengthens. These observations motivate
\readfirst{}, a framework that organizes reasoning and answering around
textual evidence.
Following caption- and memory-based systems \citep{zhang2024llovi,
wang2025videotree, lin2025hippomm, yeo2026worldmm}, it separates an offline
build from online inference; the build distils every channel of the video
into a multi-scale textual memory, fusing at the finest scale what is seen
and what is said within the same window. The memory reads no question, no
option and no label, so one pass serves every question that follows. At
query time, the reader uses the original language track or retrieves
textual memory.

Some answers still live only in pixels, a colour, a spatial layout, an
action nobody narrates, and where the language track is missing entirely,
frames beat text by a decisive margin. A uniform policy fails at both ends.
Withhold frames from every question and those go unanswered; attach frames to
every question and the marginal value of the addition has already turned
negative on long footage. The right unit of allocation is the question.

Humans facing the same predicament rarely re-watch hours of footage. They
consult notes, transcripts and recollections first, and return to the screen
only when their recollections conflict. A learned estimator or a tuned
threshold could make the same call, at the cost of a calibration set for
every benchmark and every reasoning model it runs on. \readfirst{} takes
disagreement as the signal instead: before committing, it re-runs the same
frozen answering function on identical evidence, and disagreement between the
two derivations signals questions the current reasoning has not resolved.
Only those escalate to a targeted visual inspection.

Extensive experiments demonstrate that \readfirst{} achieves
state-of-the-art performance across five long-video benchmarks, reaching an
average accuracy of 74.1 and surpassing the strongest multimodal memory system
under the same reasoning model. The margin does not rest on looking.
Reading alone already exceeds that system, and over 90\% of questions never
leave the text path. The framework holds under a weaker open-tier reasoning
model, placing above every system that watches frames directly. Ablation
studies further validate the effectiveness of the multi-scale textual
memory, the reading loop and the second-opinion gate.

We summarise our contributions as follows:
\begin{enumerate}
  \item We show through controlled modality ablations that a text record
  answers most long-video questions on its own while the marginal value of
  frames added at query time decays with duration and turns negative,
  providing empirical support for organizing long-video question answering
  around textual evidence.
  \item We propose \readfirst{}, a framework that organizes reasoning and
  answering around textual evidence. It transcribes perception into a
  question-independent multi-scale textual memory offline,
  fusing sight and speech at the finest scale, answers by reading alone, and
  grants pixel access to the doubting minority through a training-free
  second-opinion gate.
  \item We conduct extensive experiments on five long-video benchmarks,
  where \readfirst{} achieves state-of-the-art performance, and ablation
  studies validate the effectiveness of each component.
\end{enumerate}
\section{Related Work}
\label{sec:related}

\paragraph{Long video understanding.}
Work on longer video runs along four routes. One extends the native context
so that more frames fit a single pass \citep{internlm2025xcomposer,
zhang2024llavavideo, bai2025qwen3vl}. A second compresses what enters or
stays in the model, through hierarchical token compression
\citep{li2024videochatflash}, spatiotemporal downsampling
\citep{shen2025longvu, hwang2024everest}, visual memory compression
\citep{song2024moviechat, he2024malmm}, consolidation across hybrid or
continuous time \citep{wang2025longllava, santos2025infvideo}, and
streaming schemes that hold hour-long footage in a bounded visual memory
\citep{chen2026streamingtom, song2026causalmem, sun2026omnimem}. A third
selects where a fixed budget looks, from adaptive keyframe sampling
\citep{tang2025aks} to inference-time active perception \citep{ma2026vap}.
A fourth sharpens temporal reasoning through post-training
\citep{wang2025timer1, wang2025videorts}. These directions improve visual
processing and temporal reasoning.
\readfirst{} examines how far existing textual evidence can directly
support answers and organizes long-video question answering around that
evidence.

\paragraph{Memory-based video agents.}
A second family answers by search, pairing a language model with tools or
memory. Frame-seeking agents iteratively locate the windows a question
needs \citep{videoagent2024, fan2024videoagentmem, xie2025videomtr,
ouyang2025conan, rewatch2024}, and later designs add
exploration-exploitation policies, hypothesis verification, interactive
perception and programmatic probing \citep{yang2025eea, wang2026thinkverify,
li2025cognigpt, rauf2026hpp}. On the memory side, tool-chained egocentric
reasoners \citep{tian2025egor1}, hippocampus-inspired and lifelong stores
\citep{lin2025hippomm, long2026m3agent, kim2026maegoqa, chen2026lifelong},
and hierarchical or graph-structured memories with agentic retrieval
\citep{yin2026videoarm, chen2026memdreamer} extend the family. WorldMM
\citep{yeo2026worldmm} maintains episodic, semantic, and visual memory
banks and selects among them during retrieval. \readfirst{} assembles
evidence from existing textual records to form an answer. When reasoning
leaves the question unresolved, it adds visual observations from relevant
video segments to the evidence already gathered.

\paragraph{Language-based video understanding.}
A third line converts video to language and reasons over the text, as in
Socratic composition \citep{zeng2023socratic}. LLoVi \citep{zhang2024llovi}
demonstrates long-range video reasoning by reading descriptions of short
clips. VideoTree \citep{wang2025videotree} adaptively organizes visual
content and generates descriptions according to the question, while
DrVideo \citep{ma2025drvideo} retrieves key frames through a textual
document and uses those frames to augment the document.
Retrieval-augmented systems extend
the line, fetching evidence per question with neural encoders
\citep{guo2024lightrag, gutierrez2024hipporag, luo2024videorag,
jeong2025videorag, xu2025evrag, xue2025adavideorag, shen2025vgent}. Yet a
recent audit literature documents how much of the language channel this
stack leaves unused. Benchmarks never required listening, so systems ship
without speech encoders \citep{kim2025listen}; audio pathways prove
vestigial once text shortcuts disappear \citep{yang2025acvubench}; and
subtitles rank among the densest available signals yet go routinely ignored
\citep{fang2024mmbenchvideo}. \readfirst{} organizes speech and visual
observations into a reusable
multi-scale textual memory and uses these records to support reasoning
and answering. We further measure the share of questions answered using
textual evidence alone and the contribution of additional visual
observations to the remaining questions.
\section{\readfirst{}: Reading First, Looking on Doubt}
\label{sec:method}

\begin{figure}[tbp]
\centering
\includegraphics[width=\textwidth]{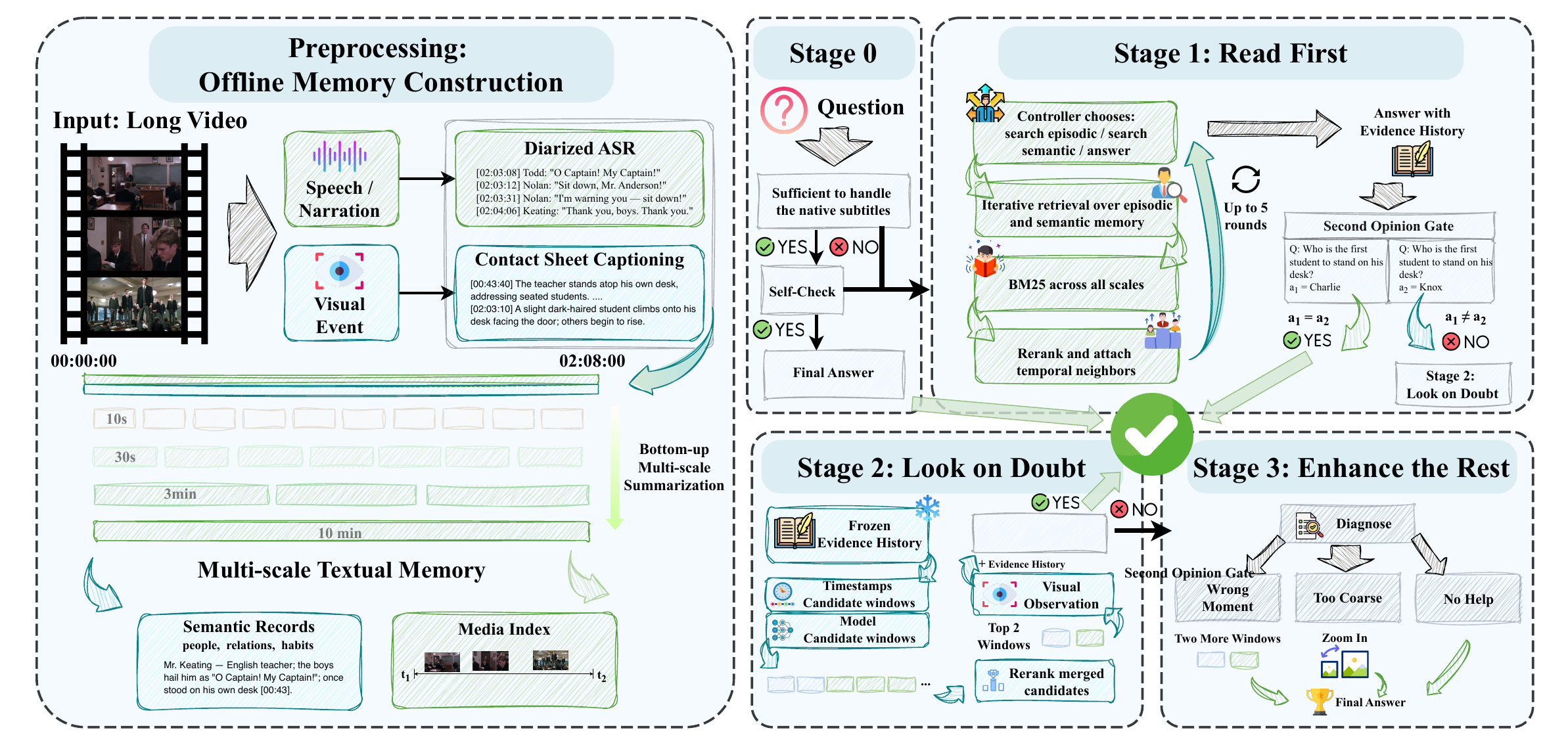}
\caption{\textbf{The \readfirst{} framework.} \readfirst{} organizes
answering around textual evidence and integrates further visual
observations with the evidence already gathered. Offline, one pass per
video distils diarized speech and captioned sight into a multi-scale
textual memory, alongside semantic records and a media index that only
the gated stages read. Online, Stage~0 reads a transcript that fits whole
and commits its answer if the self-check accepts it; remaining questions
enter Stage~1 (\emph{Read First}), which retrieves
and answers from the memory alone; the second-opinion gate re-derives
the answer from identical evidence and commits on agreement;
disagreement enters Stage~2 (\emph{Look on Doubt}), a bounded
verdict-free inspection, and any residual split enters Stage~3
(\emph{Enhance the Rest}), which fetches once more and commits
unconditionally.}
\label{fig:framework}
\end{figure}

\subsection{Overview}
\label{sec:overview}

\readfirst{} assembles textual evidence to form an answer and integrates
visual observations from relevant video segments when reasoning leaves
the question unresolved. Figure~\ref{fig:framework} overviews the pipeline.
An offline pass runs once per video and distils every channel,
speech, visual events and on-screen text, into a multi-scale textual
memory (\S\ref{sec:memory}). At query time, Stage 0 reads a transcript
that fits whole and uses a self-check to decide whether to commit its
answer (\S\ref{sec:native}). Remaining questions enter Stage 1,
\emph{Read First}, a reading loop that gathers
evidence from the memory through iterative retrieval
(\S\ref{sec:reader}). Before the loop's answer commits, a second-opinion
gate re-derives it from identical evidence (\S\ref{sec:gate}). Questions
the gate flags enter Stage 2, \emph{Look on Doubt}, a targeted
inspection on frozen evidence (\S\ref{sec:escalation}), and the residue
on which two fused derivations still disagree enters Stage 3,
\emph{Enhance the Rest}, which diagnoses the conflict, fetches once
more, and commits the final derivation unconditionally
(\S\ref{sec:enhance}).

\subsection{Offline memory construction}
\label{sec:memory}

Questions about a video arrive many at a time while the footage itself
never changes, so we perform perception once, offline, and share the
result across every question that follows:
\begin{equation}
\mathcal{M} \;=\; \bigcup_{s \in \mathcal{S}} \Phi_s(V),
\qquad
\mathcal{S} \subseteq \{10\,\mathrm{s},\, 30\,\mathrm{s},\, 3\,\mathrm{min},\,
10\,\mathrm{min},\, 1\,\mathrm{h}\},
\label{eq:memory}
\end{equation}
where $\Phi_s$ converts each window of video $V$ at scale $s$ into a
text record. Three record types compose the memory.

\textbf{Episodic records.} At the finest scale, $\Phi$ captions every
10-second segment from a 1\,fps contact sheet and merges what is visible
with what is spoken in the same window. A locally run diarized ASR model
\citep{moss2026transcribe} transcribes the speech, and its acoustic
alignment attaches each utterance to the window in which it was spoken,
so that a single record describes one moment across sight and sound.
Each record names the visual events, the words, the entities present and
any on-screen text. Coarser scales then summarise bottom-up, each summary
citing the finer records it distils, which keeps every scale traceable
to the footage below it and gives retrieval a granularity to match
whatever span a question asks about. Hour-scale video runs this ladder
from 10\,s to 10\,min, and week-long egocentric video from 30\,s to
1\,h.

\textbf{Semantic records.} Statements about people, relations and habits
carry the knowledge that recurs across a recording rather than living at
one timestamp. The egocentric sets ship with a pre-built semantic bank;
elsewhere, a single text call derives these statements at query time from
episodic records the reader has already cited, so semantic memory grows
out of used evidence rather than pre-computed speculation.

\textbf{The media index.} A final index maps any time range back to its
frames. Only the gated stages read it, so pixels stay reachable without
ever entering the text path.

\subsection{Stage 0: reading whole before retrieving}
\label{sec:native}

When a transcript fits within the context, reading it whole preserves
connections across its segments. An iterative loop reads a transcript
as retrieved fragments, and what a
single pass would surface can vanish between them. Therefore, when the
video behind a question carries a transcript within a budget of 32k
tokens, \readfirst{} first attempts to answer before retrieval. A frozen
answering function $F$, shared by every stage that follows, reads the flat,
timestamped transcript in one pass and answers, and a brief self-check
reads the same transcript and judges whether it settles the question.
Questions the check declines, together with those whose transcript is missing
or over budget, enter the reading loop.

\subsection{Stage 1: Read First}
\label{sec:reader}

For the questions that remain, the memory is far too large to read whole,
so the reading loop assembles the evidence each question needs over at
most five retrieval rounds. In each round, a controller decides whether
to search the episodic bank, to search the semantic bank, or to answer;
the action space holds nothing else, so the reader can only read. The
loop opens by retrieving with the question itself, and answering becomes
available from the second round.

A search runs against every scale of the memory at once. The query
expands with simple word-form variants, and full-bank BM25 on CPU
\citep{robertson1994okapi} scores every record. Recall keeps a fixed
candidate budget per scale, so that a one-line hour summary survives
alongside thousands of 10-second captions, and a single answer-free call
reranks the candidates, seeing each record's scale, span and text but
never the question's options, and free to select nothing. Selected
records attach their immediate temporal neighbours, restoring the
context around events that cross window boundaries; questions that cite
an explicit playback time anchor retrieval to that moment; and a failed
call enters the history as an explicit error record, so the loop
continues rather than silently retrying. Text retrieval uses BM25 on
CPU, requiring neither a vector database nor GPU-based embedding computation.

Writing the controller as $\pi$, the query it issues in round $k$ as
$u_k$, and the retriever as $\rho_{\mathcal{M}}$, the loop compounds
an evidence history $h$ for the question $q$:
\begin{equation}
u_k = \pi(q,\, h_{k-1}), \qquad
h_k = h_{k-1} \oplus \big(u_k,\; \rho_{\mathcal{M}}(u_k)\big),
\label{eq:reader}
\end{equation}
and when the loop ends, because the controller elects to answer or the
round budget is spent, the frozen function $F$ of \S\ref{sec:native}
reads the final history and produces the reader's answer $a_1 = F(h)$.

\subsection{The second-opinion gate}
\label{sec:gate}

The reading loop ends with an answer, and the system must then decide,
per question, whether that answer warrants a look. Learned
confidence or a tuned threshold could make this decision, but both must
recalibrate whenever the benchmark or the reasoning model changes. We
instead derive the answer a second time from the same evidence,
$a_2 \sim F(h)$, and escalate only on disagreement:
\begin{equation}
\textsc{fire} \;=\; \mathbb{1}\!\left[\,a_1 \neq a_2\,\right].
\label{eq:gate}
\end{equation}
Disagreement indicates that the model has not reached a consistent
judgment from the available evidence. The system uses this signal to
continue gathering evidence. Three properties follow,
measured in \S\ref{sec:ablations} and Appendix~\ref{app:gate}. The gate is calibration-free,
since it compares two answers for equality and interprets no scalar. It
is adaptive, since firing tracks whatever makes this model unstable on
this data. And it is model-conditional, since a weaker model fires more often. Questions that pass
commit $a_1$ unchanged, and only the disagreeing minority proceeds to
visual inspection.

\subsection{Stage 2: Look on Doubt}
\label{sec:escalation}

Stage 2 adds targeted visual observations to the evidence gathered during
reading. The same answering function combines the existing clues with the
new observations to answer again. Three commitments guide this process.

\textbf{Frozen evidence.} The loop inherits the reader's evidence
history wholesale and issues no new memory searches. This isolates
whether visual observations improve answering from fixed textual evidence;
repeating retrieval would confound the comparison with a different
selection of records.

\textbf{Blinded targeting.} Candidate time windows arrive from two
channels, a code channel that reads timestamps off the inherited
evidence and a model channel that proposes complementary ranges from a
coarse overview of the bank. The merged candidates lose their origin
labels before a single verification call ranks them, so a model-proposed
range earns no deference over a code-derived one, and the top two
windows $w^{\star}_{1:2}$ render as eight-frame contact sheets.

\textbf{Verdict-free inspection.} The inspection informs the final
decision rather than making it, so each inspected window yields a
bounded textual observation of what is visible instead of a verdict:
\begin{equation}
o \;=\; \Omega\!\left(w^{\star}_{1:2}\right), \qquad
a \;=\; F\!\left(h \oplus o\right),
\label{eq:escalate}
\end{equation}
where $\Omega$ describes the rendered windows and its observations
append to the frozen history as text, so that $F$ re-derives the answer
from text and observation together rather than from a glimpse of pixels
alone. Two independent derivations of $F$ over the extended history then
decide the commit. Agreement ends the question, and the residue on which
the two still disagree enters Stage 3.

\subsection{Stage 3: Enhance the Rest}
\label{sec:enhance}

Disagreement that survives inspection means the vision already gathered
did not settle the question, and the useful next step depends on why. A
single diagnosis call therefore classifies the residual conflict into one
of three causes: the inspected windows sit at the wrong moment, the inspection hit the
right moment but too coarsely, or no further vision is likely to help. Each cause routes to its own fetch. The first fetches up to two new
windows from the candidates the earlier cap set aside; the second zooms
into the closest inspected window, magnifying its frames spatially; the
third fetches nothing visual. Every route also widens the local
transcript around the target window. A last derivation of $F$ over
everything gathered then commits as the final answer,
unconditionally.
\section{Experiments}
\label{sec:experiments}

\subsection{Setup}
\label{sec:setup}

\textbf{Benchmarks.} We evaluate on five long-video suites. EgoLife
\citep{yang2025egolife} records a shared household for a full week
through head-mounted cameras and asks about events days apart. Ego-R1
\citep{tian2025egor1} poses multi-step reasoning over week-scale
egocentric footage. HippoVlog \citep{lin2025hippomm} collects
vlogs of everyday activities and travel, most twenty to forty minutes
long. LVBench
\citep{wang2024lvbench} spans hour-long web videos across diverse
genres, and Video-MME Long \citep{fu2024videomme} holds the 30-to-60
minute split of a general video benchmark, with native subtitles.
Together they pose 4{,}194 four-way multiple-choice questions.

\textbf{Models.} \readfirst{} runs with GPT-5 as its main reasoning
model, the same model that powers the strongest published baseline,
WorldMM-GPT, so the headline comparison holds the reasoning model fixed. A second configuration substitutes the
open-tier MiniMax-M3 \citep{minimax2026m3} with everything else
unchanged, testing whether the
framework survives a weaker reasoning model.

\textbf{Baselines.} We benchmark against fifteen strong published
systems spanning three paradigms: frontier and open video LLMs with
direct frame access, led by GPT-5 and Gemini \citep{openai2025gpt5,
google2025gemini, bai2025qwen3vl, li2024videochatflash, wang2025timer1,
wang2025videorts}; retrieval-augmented systems \citep{guo2024lightrag,
gutierrez2024hipporag, luo2024videorag, yang2025egolife}; and multimodal
memory agents \citep{tian2025egor1, lin2025hippomm, long2026m3agent},
culminating in WorldMM \citep{yeo2026worldmm}, the state of the art on
these suites.

\subsection{Main results}
\label{sec:main-results}

\begin{table}[tbp]
\caption{\textbf{Main results on five long-video benchmarks.} We
compare \readfirst{} against fifteen strong published systems
\citep{yeo2026worldmm} spanning direct frame access, retrieval
augmentation and multimodal memory. Average is the mean over the five
benchmarks, and \textbf{bold} marks the best per column. \readfirst{}
sets the state of the art with the best average accuracy.}
\label{tab:main}
\small
\setlength{\tabcolsep}{2.5pt}
\begin{center}
\begin{tabular}{lcccccc}
\toprule
System & EgoLife & Video-MME (L) & Ego-R1 & HippoVlog & LVBench & Average \\
\midrule
\rowcolor{palapricot!50}
\multicolumn{7}{l}{\emph{Video LLMs (direct)}}\\
Qwen3-VL-8B~\citep{bai2025qwen3vl} & 38.6 & 61.0 & 35.7 & 74.4 & 48.3 & 51.6 \\
Gemini 2.5 Pro~\citep{google2025gemini} & 46.4 & 55.7 & 46.7 & 72.0 & 57.0 & 55.6 \\
GPT-5~\citep{openai2025gpt5} & 48.6 & 74.3 & 46.3 & 75.7 & 60.4 & 61.1 \\
VideoChat-Flash~\citep{li2024videochatflash} & 34.2 & 44.1 & 42.7 & 58.0 & 33.2 & 42.4 \\
Time-R1~\citep{wang2025timer1} & 48.8 & 37.6 & 48.0 & 54.6 & 31.1 & 44.0 \\
Video-RTS~\citep{wang2025videorts} & 48.2 & 47.9 & 47.4 & 59.0 & 39.8 & 48.6 \\
\midrule
\rowcolor{palapricot!50}
\multicolumn{7}{l}{\emph{Retrieval-augmented}}\\
LightRAG~\citep{guo2024lightrag} & 48.8 & 46.6 & 52.3 & 47.4 & 30.4 & 45.1 \\
HippoRAG~\citep{gutierrez2024hipporag} & 59.6 & 52.1 & 56.0 & 63.2 & 54.0 & 57.0 \\
Video-RAG~\citep{luo2024videorag} & 55.4 & 55.4 & 49.7 & 65.1 & 33.1 & 51.7 \\
EgoRAG~\citep{yang2025egolife} & 52.0 & 41.1 & 49.0 & 57.5 & 32.2 & 46.4 \\
\midrule
\rowcolor{palapricot!50}
\multicolumn{7}{l}{\emph{Memory \& agent systems}}\\
Ego-R1~\citep{tian2025egor1} & 53.0 & 42.7 & 52.0 & 58.8 & 34.1 & 48.1 \\
HippoMM~\citep{lin2025hippomm} & 54.6 & 41.6 & 53.0 & 71.9 & 38.2 & 51.8 \\
M3-Agent~\citep{long2026m3agent} & 53.5 & 55.3 & 52.0 & 65.5 & 49.3 & 55.1 \\
WorldMM-8B~\citep{yeo2026worldmm} & 56.4 & 66.0 & 52.0 & 69.7 & 55.4 & 59.9 \\
WorldMM-GPT~\citep{yeo2026worldmm} & 65.6 & 76.6 & 65.3 & 78.3 & 61.9 & 69.5 \\
\midrule
\rowcolor{palapricot!50}
\multicolumn{7}{l}{\emph{Ours (text-first)}}\\
\readfirst{} --- MiniMax (ours) & 55.6 & 73.4 & 69.0 & 80.0 & 62.8 & 68.2 \\
\rowcolor{palblue!45}
\readfirst{} --- GPT-5 (ours) & \textbf{67.4} & \textbf{79.9} & \textbf{72.7} & \textbf{81.1} & \textbf{69.6} & \textbf{74.1} \\
\bottomrule
\end{tabular}
\end{center}
\end{table}

From the evaluation across the five benchmarks, presented in
Table~\ref{tab:main}, we draw three findings.

\textbf{Limits of perception-first baselines.} Across the three
baseline paradigms, accuracy tracks the evidence that reaches the
reasoning model rather than the model's capacity. GPT-5 with direct
frame access reaches 61.1 on a budget that covers a vanishing fraction
of hour-long footage, and WorldMM-GPT reaches 69.5, the strongest
published result, by retrieving evidence per question while still
keeping perception inside the query loop. The binding constraint on
these suites is therefore the evidence assembled for reasoning.

\textbf{Effectiveness and generality of \readfirst{}.} Our method
achieves state-of-the-art performance, reaching an average accuracy of
\textbf{74.1}, the best among all seventeen systems, surpassing the
strongest multimodal memory system by $+4.6$ under the same reasoning
model and winning all five datasets, with margins running from $+1.8$ on
EgoLife to $+7.7$ on LVBench. Notably, with the open-tier MiniMax-M3 substituted in, \readfirst{}
still reaches 68.2, above every system with direct frame access, which
attests that the framework rather than the reasoning model carries the
result.

\begin{table}[tbp]
\caption{\textbf{Reading versus the full system.} Read is the reader's
answer before any visual stage, Full is the deployed system with gated
escalation, and Resolved is the share of questions answered without
decoding a single pixel, the transcript-branch acceptances plus the
questions whose gate never fires, on identical questions under both
reasoning models. Reading alone already clears the
strongest multimodal baseline with GPT-5, and both models resolve most
questions without any visual stage.}
\label{tab:ladder}
\small
\begin{center}
\begin{tabular}{lcccccc}
\toprule
& \multicolumn{3}{c}{GPT-5} & \multicolumn{3}{c}{MiniMax-M3} \\
\cmidrule(lr){2-4} \cmidrule(lr){5-7}
Dataset & Read & Full & Resolved & Read & Full & Resolved \\
\midrule
EgoLife & 64.40 & 67.40 & 90.0\% & 53.20 & 55.60 & 70.2\% \\
Video-MME (L) & 79.44 & 79.89 & 96.9\% & 72.89 & 73.44 & 93.6\% \\
Ego-R1 & 71.67 & 72.67 & 91.7\% & 66.67 & 69.00 & 81.3\% \\
HippoVlog & 80.31 & 81.15 & 96.5\% & 78.44 & 80.00 & 93.2\% \\
LVBench & 68.58 & 69.62 & 93.5\% & 61.54 & 62.84 & 84.3\% \\
\midrule
\textbf{Average} & \textbf{72.88} & \textbf{74.15} & \textbf{93.7\%}
& \textbf{66.55} & \textbf{68.18} & \textbf{84.5\%} \\
\bottomrule
\end{tabular}
\end{center}
\end{table}

\textbf{Reading carries the result.} We separate reading from looking
on the same 4{,}194 questions in Table~\ref{tab:ladder}. Before any
visual stage runs, the reader scores an average of \textbf{72.9},
$+11.8$ over the same model watching the video directly and already
above the strongest multimodal baseline, and on average 93.7\% of
questions resolve without decoding a single pixel, never below 90\% on any
single benchmark. Under MiniMax-M3 the division of labour is the same, reading
resolving 84.5\% of them on average, so the division is a property of the
framework rather than of one model. The weaker model's gate also fires
more than twice as often, and the two models' escalated sets overlap
$2.39\times$ beyond chance, which reads as doubt tracking difficulty
conditioned on the model that reads: the same rule grants a weaker
reader more looking. \S\ref{sec:ablations} quantifies what that
looking adds.

\subsection{Ablation studies and analysis}
\label{sec:ablations}

To validate the mechanisms underpinning \readfirst{}, we ablate the three
decisions the design makes, namely what goes into memory, how long the
reader searches it, and when to escalate. Unless stated otherwise,
ablations run with GPT-5 on EgoLife's 500 frozen questions under the
main configuration.

\begin{table}[tbp]
\begin{minipage}[t]{0.48\textwidth}
\caption{\textbf{Component ablation.} We report the impact of
incrementally adding each component, starting from the raw transcript in
a single call, with parenthesised values giving the gain over the
preceding rung. Accuracy climbs at every rung, confirming that each
component contributes to the final margin.}
\label{tab:ladder-ablation}
\small
\begin{center}
\begin{tabular}{lc}
\toprule
Configuration & Accuracy \\
\midrule
Transcript in context & 52.4 \\
$+$ multi-scale memory & 57.4~\dlt{$+5.0$} \\
$+$ distilled captions & 64.4~\dlt{$+7.0$} \\
$+$ gated escalation & \textbf{67.4}~\dlt{$+3.0$} \\
\bottomrule
\end{tabular}
\end{center}
\end{minipage}
\hfill
\begin{minipage}[t]{0.48\textwidth}
\caption{\textbf{Escalation trigger ablation.} Comparison
between a confidence-based gate, which escalates when the model reports
low certainty, and the second-opinion gate. The second opinion answers
more accurately while firing less often.}
\label{tab:gate-ablation}
\small
\begin{center}
\begin{tabular}{lcc}
\toprule
Trigger & Accuracy & Fire rate \\
\midrule
Confidence & 64.6 & 12.8\% \\
Second opinion & \textbf{67.4}~\dlt{$+2.8$} & 10.0\% \\
\bottomrule
\end{tabular}
\end{center}
\end{minipage}
\end{table}

\paragraph{Component ablation.} Table~\ref{tab:ladder-ablation} validates
that the margin stems from the framework's components rather than from the
reasoning model, by rebuilding the system one component at a time and
holding the model, the questions and the policy fixed. The bare model
reading the raw transcript in a single call reaches 52.4. Restructuring
the same speech into the multi-scale memory raises accuracy to 57.4
($+5.0$), as retrieval over scale-matched records replaces one diluted
context. Adding the captions distilled from frames raises it to 64.4
($+7.0$), showing how offline perception supplies textual evidence for
answering. Attaching the gated escalation completes
the system at 67.4 ($+3.0$),
recovering questions the text leaves open. Each component contributes a measured gain on top of the ones before
it, validating that every design in the framework is both purposeful and
effective.

\begin{figure}[tbp]
\begin{minipage}[t]{0.48\textwidth}
\vspace{0pt}
\centering
\includegraphics[width=\linewidth]{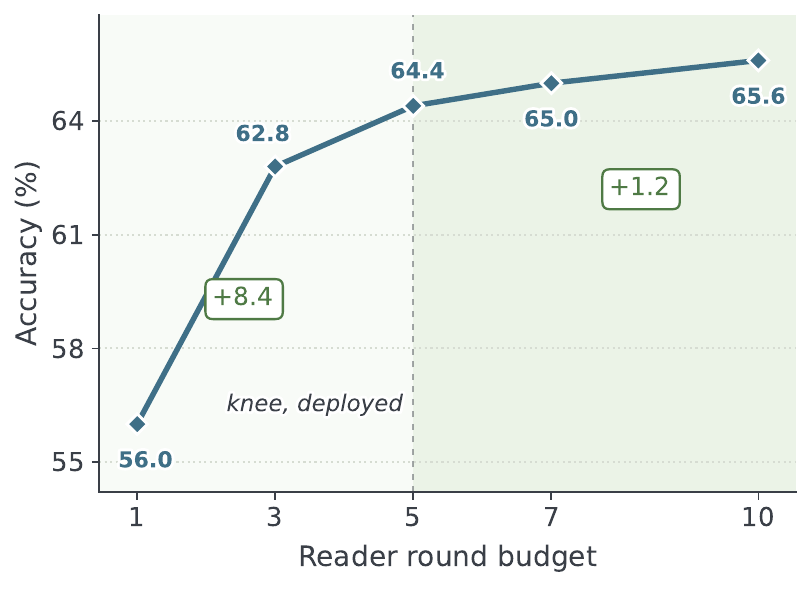}
\caption{\textbf{Reading-loop budget.} Accuracy climbs steeply up to
the deployed five rounds, $+8.4$ points from one round to five, and
barely beyond, $+1.2$ across seven and ten, while the retrieval spent
per question keeps growing; five rounds balances accuracy against
cost.}
\label{fig:rounds-budget}
\end{minipage}\hfill
\begin{minipage}[t]{0.48\textwidth}
\vspace{0pt}
\makeatletter\def\@captype{table}\makeatother
\small
\setlength{\tabcolsep}{4pt}
\centering
\caption{\textbf{What the visual stages add.} Accuracy as each visual
stage joins the reader. The All column averages the five benchmarks, and
the Escalated column pools the 237 questions the gate escalates.}
\label{tab:stage-add}
\begin{tabular}{lcc}
\toprule
Configuration & All & Escalated \\
\midrule
Reading alone & 72.88 & 34.2 \\
$+$ Stage 2 & 73.86 & 51.1 \\
$+$ Stage 3 & \textbf{74.15} & \textbf{53.6} \\
\bottomrule
\end{tabular}
\par
\end{minipage}
\end{figure}

\paragraph{Reading-loop budget.} Figure~\ref{fig:rounds-budget} asks
where the retrieval budget should sit by deploying the reader
independently at one, three, five, seven and ten rounds. Accuracy climbs
steeply up to the deployed five, $+8.4$ from one round to five, then
nearly stops, with the two budgets beyond adding $+1.2$ between them
while the retrieval spent per question keeps growing. The
deployed budget therefore balances accuracy against cost: below five the
reader leaves accuracy on the table, and beyond five every additional
round buys little at full price.

\paragraph{Escalation trigger.} Table~\ref{tab:gate-ablation} validates
the disagreement trigger against the standard alternative, a
confidence-based gate that asks the model how sure it is and escalates
below a threshold. The second opinion reaches 67.4 against 64.6 for
confidence, a $+2.8$ margin, while firing on fewer questions, 10.0\%
against 12.8\%. Comparing two derivations for equality therefore selects
escalation targets better than a verbalised scalar, with nothing to
calibrate.

\paragraph{What the visual stages add.} Table~\ref{tab:stage-add}
prices the two visual stages on top of reading across the five
benchmarks. The gated look
contributes $+0.98$ points of average accuracy and Stage 3 a further
$+0.29$. The aggregate understates the effect, because escalation only
touches the questions the gate selects: on the 237 escalated questions
the reader scores 34.2, Stage 2 raises this to 51.1, and Stage 3 reaches
53.6. Further inspection thus helps resolve questions left open by reading. Part of that lift is selection rather
than perception, since the look both
adds observations and re-derives the answer, and
Appendix~\ref{app:gate} bounds the two shares with controls the trace
already records.
\section{Conclusion}
\label{sec:conclusion}

This work examines textual evidence and added visual input in long-video
question answering.
Measured at scale, answering from the language track alone strengthens
with duration while answering from visual input collapses, and the marginal
value of visual input added to the text turns negative. We therefore
propose \readfirst{}, which distils perception offline into multi-scale
textual memory, organizes answering around textual evidence, and integrates
visual observations when reasoning leaves questions unresolved. Across five long-video
benchmarks, reading alone surpasses the strongest multimodal memory
system, the full system sets the state of the art, and ablations
validate each component. We hope this work encourages answering from textual
evidence and integrating visual observations for unresolved questions.

\FloatBarrier

\clearpage
\appendix
\section{The Modality Ablation: Protocol and Statistics}
\label{app:esuite}

\paragraph{Protocol.} The three cells share one prompt, the official
Video-MME evaluation template copied verbatim, subtitle block, question,
options and the closing ``The best answer is:'', answered by MiniMax-M3
at temperature 0, taking the first A--D letter in the reply. The vision
cells sample 16 frames uniformly at $t_i=(i+0.5)/N\cdot D$, resized to
448 pixels on the long side at JPEG quality 80 and passed inline; the
subtitle block enters untruncated, and the longest realised prompt holds
15.6k tokens. Every question counts toward accuracy, and a cell that
returns no valid answer counts as wrong.

\paragraph{Repairs and reversals.} The marginal gain in
Figure~\ref{fig:motivation} is the net of two flows, questions the text
answered wrongly that become correct once frames are added, and
questions it answered correctly that become wrong. Measured as rates,
the two behave differently as duration grows. On Video-MME the share of
text errors that added frames repair falls from 60.5\% on the shortest
clips through 39.6\% and 34.1\% to 18.2\% at 45 to 60 minutes, while the
share of correct text answers that change holds between 15.1\% and
25.1\% at every tier. HippoVlog repeats the pattern over its narrower
range, repairs falling from 47.2\% to 26.3\% against reversals of 8.2\%
to 11.9\%. The text is also right more often as videos lengthen, so the
reversal share applies to a growing pool of correct answers while a
shrinking repair share applies to a shrinking pool of errors, and the
net crosses zero.

\paragraph{Language-track provenance.} Video-MME releases official
subtitles for part of its collection, and its remaining videos carry
third-party ASR transcripts. The other four suites use
transcripts from the diarized model of \S\ref{sec:memory} throughout;
external speech models transcribe and do nothing else, and answering,
retrieval and selection run on the reasoning models of
\S\ref{sec:setup}. The dense visual captions of the hour-scale suites
are distilled from frames by MiniMax-M3, and the egocentric suites
build on the EgoLifeCap captions released with EgoLife.

\paragraph{Frame selection.} Uniform sampling is one way to spend a
frame budget, and two further arms spend the same sixteen frames on
selected windows, so that the vision cells of
Figure~\ref{fig:motivation} carry the strongest configuration we found
rather than the simplest. The self-directed arm skims eight uniform
frames, lets the model nominate up to five windows from what it saw,
and spends its remaining eight inside them; the text-directed arm
nominates windows from the subtitles, spends all sixteen inside them,
and keeps the subtitles present at answer time.

\begin{table}[tbp]
\caption{\textbf{Frame selection.} Accuracy of two arms that select
which windows a fixed sixteen-frame budget goes to, against uniform
sampling. The self-directed arm skims eight frames, nominates windows
and spends its remaining eight inside them; the text-directed arm
nominates windows from the subtitles and spends all sixteen inside
them. Each pair is scored on the questions both of its arms answered,
1{,}759 for frames only and 1{,}854 for text plus vision, so the uniform
columns here stand on smaller sets than Figure~\ref{fig:motivation}.
Uniform sampling is the stronger configuration on both channels.}
\label{tab:gaze}
\small
\begin{center}
\begin{tabular}{lcccc}
\toprule
& \multicolumn{2}{c}{Frames only} & \multicolumn{2}{c}{Text + Vision} \\
\cmidrule(lr){2-3} \cmidrule(lr){4-5}
Duration (min) & Uniform & Self-directed & Uniform & Text-directed \\
\midrule
0--2 & 70.7 & 60.9 & 72.4 & 72.1 \\
2--18 & 55.3 & 51.7 & 66.8 & 66.8 \\
30--45 & 53.0 & 50.2 & 70.9 & 67.2 \\
45--60 & 43.1 & 44.5 & 60.4 & 63.4 \\
\midrule
\textbf{Pooled} & \textbf{57.1} & 52.7 & \textbf{68.4} & 67.6 \\
\bottomrule
\end{tabular}
\end{center}
\end{table}

Table~\ref{tab:gaze} reports both against uniform sampling.
Self-direction trails at every tier but one. Text-direction
matches uniform sampling up to eighteen minutes, then loses 3.7 points
from thirty to forty-five minutes and gains 3.0 from forty-five to
sixty. Uniform sampling remains the stronger configuration on
both channels, and it is the configuration
Figure~\ref{fig:motivation} reports.

\section{Evaluation Details}
\label{app:accounting}

\paragraph{Question sets.} The five suites pose 500 questions on
EgoLife, 900 on Video-MME Long, 300 on Ego-R1, 960 on HippoVlog and
1{,}534 on LVBench, 4{,}194 in total. HippoVlog publishes 1{,}000
questions over 25 videos at forty each; one video has been withdrawn
from its public source, so its forty questions, ten from each of the
benchmark's four categories, cannot be evaluated, and the remaining 24
videos are evaluated in full.

\begin{table}[tbp]
\caption{\textbf{The transcript branch.} Accepted is the share of
questions the branch settles from the transcript before any loop
runs, and Accuracy is how those questions score. The branch reaches no
question on the egocentric suites, whose transcripts exceed its budget.}
\label{tab:stage0}
\small
\begin{center}
\begin{tabular}{lcccc}
\toprule
& \multicolumn{2}{c}{GPT-5} & \multicolumn{2}{c}{MiniMax-M3} \\
\cmidrule(lr){2-3} \cmidrule(lr){4-5}
Dataset & Accepted & Accuracy & Accepted & Accuracy \\
\midrule
Video-MME (L) & 76.1\% & 86.0 & 75.9\% & 78.5 \\
HippoVlog & 47.8\% & 94.3 & 50.9\% & 91.0 \\
LVBench & 31.9\% & 78.9 & 31.9\% & 70.4 \\
EgoLife & 0.0\% & -- & 0.0\% & -- \\
Ego-R1 & 0.0\% & -- & 0.0\% & -- \\
\midrule
\textbf{Overall} & \textbf{38.9\%} & & \textbf{39.6\%} & \\
\bottomrule
\end{tabular}
\end{center}
\end{table}

\paragraph{The transcript branch.} Two mechanisms keep a question away
from pixels, the transcript branch of \S\ref{sec:native} and the gate
of \S\ref{sec:gate}, and Table~\ref{tab:stage0} separates them.
Whether the branch reaches a question at all is a property of the
footage: it settles three quarters of Video-MME Long, half of
HippoVlog and a third of LVBench, and nothing on the week-scale
egocentric suites, whose transcripts run past its budget on every
question. Under GPT-5 and measured against the reading loop on the same
questions, the branch answers higher on Video-MME Long, 86.0 against 83.6, and on
HippoVlog, 94.3 against 92.8, and lower on LVBench, 78.9 against 81.2.
The remainder passes to the
reading loop, where the gate fires on 9.3\% of questions under GPT-5
and 22.5\% under MiniMax-M3.

\paragraph{Transcript in context.} The first row of
Table~\ref{tab:ladder-ablation} hands the answering function every
transcript line before the question's query time in one call, with no
memory and no retrieval. EgoLife's transcripts run past the 64k-token
budget this row allows, so it thins them at a uniform stride that ignores
the question, and the median question sees a quarter of its transcript.

\section{Gate Analysis}
\label{app:gate}

This appendix reports how the gate's firing tracks the reader it
monitors, measured with the transcript branch disabled so that every
question passes through the reading loop and its gate.

\begin{table}[tbp]
\caption{\textbf{Gate adaptivity across datasets.} Firing tracks the
reader's true error rate per dataset at a near-constant ratio, with no
per-dataset parameters.}
\label{tab:adaptivity}
\small
\begin{center}
\begin{tabular}{lccc}
\toprule
Dataset & Fire rate & Reader error rate & Ratio \\
\midrule
EgoLife & 10.0\% & 35.6\% & 0.28 \\
Video-MME (L) & 7.7\% & 26.3\% & 0.29 \\
Ego-R1 & 8.3\% & 28.3\% & 0.29 \\
HippoVlog & 4.6\% & 20.4\% & 0.22 \\
LVBench & 7.7\% & 30.7\% & 0.25 \\
\bottomrule
\end{tabular}
\end{center}
\end{table}

Table~\ref{tab:adaptivity} reports the result. Across the five
benchmarks the gate's firing rate rises and falls with the reader's
per-benchmark error rate, and the ratio between the two stays within
0.22 to 0.29, although the gate contains no per-benchmark parameter.

\paragraph{Overlap across models.} In the deployed configuration the
gate fires on 237 of the 4{,}194 questions under GPT-5 and on 569 under
MiniMax-M3, and 77 questions fire under both. Two gates firing
independently at those rates would share
$237 \times 569 / 4{,}194 = 32.2$ questions, so the observed overlap is
$2.39\times$ that expectation.

\paragraph{Discussion.} The gate requires no calibration. A
confidence-based trigger asks the model how certain it is and escalates
below a fixed threshold, so its operating point rides on the scale the
model puts on its own certainty, a scale documented to be miscalibrated
\citep{kadavath2022language}; the ablation of \S\ref{sec:ablations}
prices that dependence at 64.6 against 67.4 while firing on more
questions. An equality test between two sampled answers carries no
threshold to calibrate. The
self-check of the transcript branch is a different instrument, judging
whether a document read in full settles the question rather than scoring
confidence in an answer, and the questions it commits answer at 86.0
against the configuration's 79.9 overall on Video-MME.

\begin{table}[tbp]
\caption{\textbf{The visual stages on the escalated subset.} Accuracy
on the 237 questions the deployed GPT-5 configuration escalates, as each
visual stage joins the reader's answer. The third text draw is a control:
it spends one more call on the same evidence history and receives nothing
new.}
\label{tab:escalation}
\small
\begin{center}
\begin{tabular}{lc}
\toprule
& Accuracy \\
\midrule
Reader's answer $a_1$ & 34.2 \\
Third text draw $a_3$, no new evidence & 43.0 \\
$+$ Stage 2 & 51.1 \\
$+$ Stage 3 & \textbf{53.6} \\
\bottomrule
\end{tabular}
\end{center}
\end{table}

\paragraph{What the escalation gain contains.} The reader scores 34.2
on the questions the gate forwards against 72.88 overall, and
Table~\ref{tab:escalation} follows those questions through the visual
stages, to 53.6. How much of that climb needs new evidence? We draw the
frozen answering function a third time over each question's own evidence
history, spending one more call and receiving nothing new. This third
draw reaches 43.0, so re-deriving recovers part of the climb, while
Stage 2 is worth a further 8.1 points over it, 51 questions against 32
under McNemar, $p = 0.048$, and the deployed system 54 against 29,
$p = 0.008$.

\begin{table}[tbp]
\caption{\textbf{Where a third answer lands.} Each arm is counted over
the 237 escalated questions. Departures are the questions on which the
arm returns an answer that is neither $a_1$ nor $a_2$, and the next
column counts how many of those fall on the 67 questions whose correct
answer is neither. Expected applies the $28.3\%$ base rate to the
departures, and $p$ is a one-sided exact binomial test against that rate.}
\label{tab:placement}
\small
\begin{center}
\begin{tabular}{lcccc}
\toprule
& Departures & Both wrong & Expected & $p$ \\
\midrule
Third text draw $a_3$ & 27 & 9 & 7.6 & 0.35 \\
Stage 2 & 28 & 16 & 7.9 & 0.0013 \\
Deployed system & 36 & 21 & 10.2 & 0.00015 \\
\bottomrule
\end{tabular}
\end{center}
\end{table}

The gate fires only when two derivations disagree, so every escalated
question carries two candidate answers. On 170 of the 237 the correct
answer is one of the two, and on the remaining 67 it is neither. Those
67 are winnable only by returning a third answer, since nothing that
re-picks between the two standing candidates can reach them.
Table~\ref{tab:placement} counts how often each arm returns a third
answer and how many of those departures fall on the 67. The third text
draw departs from the pair on a schedule indistinguishable from chance.
Stage 2 departs at twice the chance rate on exactly the questions both
candidates missed, and the deployed system was correct on 20 of its 21
such departures. What the inspection contributes is therefore evidence
that both standing hypotheses are wrong, rather than a further draw from
the same distribution.

\paragraph{Where the gate spends the visual budget.} Whether selecting
those questions is worth doing depends on what the visual loop would
have been worth on the questions the gate passed, so we hold the gate
open and run every EgoLife question through the loop, comparing against
the deployed gate question by question.

\begin{table}[tbp]
\caption{\textbf{Where the visual loop pays.} EgoLife with MiniMax-M3
answering, comparing the deployed gate against an arm that holds the gate
open so that every question runs the visual loop. Stage 1 replays from the
deployed trace at zero model calls, so every change of answer is
attributable to the visual loop. The gate escalates $29.8\%$ of the
questions in this configuration.}
\label{tab:escalate-all}
\small
\begin{center}
\begin{tabular}{lccc}
\toprule
Questions & Reading alone & With the visual loop & Gain \\
\midrule
The gate escalates & 31.5 & 39.6 & $+8.1$ \\
The gate passes & 62.4 & 62.4 & $+0.0$ \\
\bottomrule
\end{tabular}
\end{center}
\end{table}

Table~\ref{tab:escalate-all} splits the questions by whether the
deployed gate escalated them. The visual loop is worth 8.1 points on the
questions the gate selects. On the questions it passes, forcing the loop
through repairs as many answers as it breaks and is worth nothing.
Holding the gate open spends $3.19\times$ the deployed gate's vision
calls and reaches the same accuracy, 55.6 either way. The gate directs
the visual budget at the questions that repay it.

\section{Query-Time Cost}
\label{app:cost}
This section compares the query-time cost of \readfirst{} and WorldMM
under the same reasoning model. We reproduce
WorldMM~\citep{yeo2026worldmm} from its released code and its prebuilt
EgoLife memory, answer with MiniMax-M3 on both sides, and meter every
request at the API boundary. WorldMM answers 100 questions drawn from
the 500 \readfirst{} answers. Both arms load memory built offline, and
neither charges that construction to query time.

\begin{table}[tbp]
\caption{\textbf{Query-time cost against WorldMM on EgoLife.} Both
systems answer with MiniMax-M3, a call is one request the endpoint
returned, tokens are the usage it reported, and the last row is what
each system stores on disk for one subject. \readfirst{} issues fewer
calls and holds a smaller memory, while WorldMM reads fewer tokens.}
\label{tab:cost}
\small
\begin{center}
\begin{tabular}{lcc}
\toprule
& \readfirst{} & WorldMM \\
\midrule
Calls per question  & \textbf{14.9} & 19.0 \\
Tokens per question & 93.1k & \textbf{83.9k} \\
Query-time GPU      & none & resident encoder \\
Memory on disk      & \textbf{5.4\,MB} & 985\,MB \\
\bottomrule
\end{tabular}
\end{center}
\end{table}

Table~\ref{tab:cost} reports what a deployment pays per question.
\readfirst{} issues 14.9 calls against 19.0 and holds a memory 182 times
smaller. WorldMM reads 83.9k tokens against 93.1k, approximately 10\% fewer.

That token margin is measured in a unit that cannot see all of what
WorldMM spends. Searching its visual memory encodes every query on a
resident GPU encoder, and that compute returns no tokens for the meter
to count, so the table prices a channel \readfirst{} does not run at
all as though it were free.

We repeat the comparison on hour-scale video. Video-MME publishes no
prebuilt memory, only its finest captions,
so WorldMM's multiscale summaries, episodic and semantic triples and visual
embeddings were built here with its own pipeline over 34 videos, and both
systems then answered the same 102 questions.

\begin{table}[tbp]
\centering
\caption{Query-time cost on Video-MME Long, MiniMax-M3 answering on both
sides. Same conventions as Table~\ref{tab:cost}: a call is one request the
endpoint returned, tokens are the usage it reported, and the last row is what
each system stores on disk for one video. \readfirst{} issues a fifth of the
calls, reads three fifths of the tokens and holds a memory less than half the
size.}
\label{tab:cost-videomme}
\small
\begin{tabular}{lcc}
\toprule
& \readfirst{} & WorldMM \\
\midrule
Calls per question  & \textbf{5.0}  & 24.4 \\
Tokens per question & \textbf{17.7k} & 29.6k \\
Query-time GPU      & none & resident encoder \\
Memory on disk      & \textbf{0.87\,MB} & 2.01\,MB \\
\bottomrule
\end{tabular}
\end{table}

Table~\ref{tab:cost-videomme} reports the result. \readfirst{} issues 5.0
calls against 24.4 and reads 17.7k tokens against 29.6k, and its memory takes
0.87\,MB per video against 2.01\,MB. The call ratio widens from EgoLife's
1.3$\times$ to 4.9$\times$ because 83\% of these questions never leave the
transcript: the cascade answers them in one reading pass and a review, while a
retrieval agent runs its rounds whether or not the transcript already settled
the question.

\section{Build-Time Cost}
\label{app:build}

Both query-time tables hold memory construction outside the comparison,
which is fair, since a deployment builds once and answers many times.

\begin{table}[tbp]
\caption{\textbf{Build-time cost for the same 34 Video-MME videos,
22.5 hours of footage.} Both systems build with MiniMax-M3, and a
number is the calls we metered at the endpoint, so a zero is a stage
that costs nothing because the system never builds it. WorldMM's
ten-second captions ship with its release and its visual embeddings are
GPU work that issues no calls, so neither reaches our meter and its
total is a floor. Neither system charges this construction to query
time.}
\label{tab:build-videomme}
\small
\begin{center}
\begin{tabular}{lcc}
\toprule
& \readfirst{} & WorldMM \\
\midrule
Captions from frames             & 4{,}383 & unmetered \\
Multiscale summaries and episodic triples & 701 & 19{,}577 \\
Semantic triples                 & 0 & 7{,}648 \\
Visual embeddings                & 0 & unmetered \\
\midrule
Metered calls                    & \textbf{5{,}084} & 27{,}225 \\
Metered calls per footage hour   & \textbf{226}     & 1{,}209 \\
\bottomrule
\end{tabular}
\end{center}
\end{table}

Table~\ref{tab:build-videomme} prices building the memory for the 34
Video-MME videos. \readfirst{} spends 5{,}084 calls against 27{,}225,
226 per hour of footage against 1{,}209. What separates the totals is
the graph: WorldMM extracts open information from every ten-second
caption twice, once for entities and once for triples, then
consolidates the triples a second time, while this system writes its
scale summaries and stops. On EgoLife, whose released memory covers
only the finest of four temporal granularities, extracting the other
three for that subject cost a further 2{,}238 calls.

\section{Discussion}
\label{app:discussion}

Two properties of the ablation behind Figure~\ref{fig:motivation} govern
how far its result carries.

Bounded visual access is a setting, not an assumption that sixteen
frames exhaust a video. The experiment asks what happens when the visual
evidence processed per question stays bounded while recording duration
grows, the regime every long-video system occupies whenever query-time
perception cannot scale with footage. We instantiate the regime at
sixteen frames. The budget touches only part of the figure: the
text-only curve uses no frames, and the collapse of frames alone is the
arithmetic of \S\ref{sec:introduction}. What it could distort is the margin of
frames added to the language track. The crossover at which that margin
turns negative may shift with a larger budget or a stronger selector,
and our claim is not that sixteen frames universally suffice. We ask
instead whether, under a fixed query-time visual budget, those frames
should be attached to every question at all.

The comparison is paired. The text cell and the text-plus-vision cell
receive the identical untruncated language track and differ only by the
added visual observations. Sparse sampling can explain why frames repair
fewer text errors as recordings lengthen. It does not by itself require
those frames to overturn answers the text already had right. Both flows
appear in the rates of Appendix~\ref{app:esuite}: repairs fall from
60.5\% to 18.2\% across the four tiers while reversals hold between
15.1\% and 25.1\%, and the two together carry the net marginal gain
through zero.

Allocated per question instead, the visual loop is worth 8.1 points on
the EgoLife questions the gate escalates and nothing on those it passes
(Table~\ref{tab:escalate-all}). Offline perception supplies the largest
single gain in the component ablation (Table~\ref{tab:ladder-ablation})
by turning visual information into textual evidence for answering.
Further visual inspection helps resolve questions left open by reading.

\section{Limitations}
\label{app:limitations}

\readfirst{} requires one offline build, which transcribes the speech,
distils captions from the frames, and consolidates both into a
multi-scale textual memory. That cost is not particular to this method
but a constraint the memory-based video systems share, and
Appendix~\ref{app:build} prices it against the strongest baseline, which
spends several times more. Perception is paid once and shared across
questions, so the design suits settings where a recording is queried
many times, and a single question against fresh footage does not
amortise the build.
\end{document}